\documentclass[conference]{IEEEtran}
\IEEEoverridecommandlockouts
\usepackage{comment}
\usepackage{booktabs}
\usepackage{multirow}
\usepackage{array}
\usepackage{cite}
\usepackage{amsmath,amssymb,amsfonts}
\usepackage{algorithmic}
\usepackage{graphicx}
\usepackage{textcomp}
\usepackage[table]{xcolor}
\definecolor{EASEgray}{gray}{0.92}
\usepackage{setspace}
\usepackage{hyperref}
\newcolumntype{A}{>{\centering\arraybackslash}p{10.8mm}}
\hypersetup{
    colorlinks=true,    
    citecolor=black,
    urlcolor=black,
    linkcolor=blue    
}
\def\BibTeX{{\rm B\kern-.05em{\sc i\kern-.025em b}\kern-.08em
    T\kern-.1667em\lower.7ex\hbox{E}\kern-.125emX}}
\begin{document}

\title{EASE: Guiding Vision-Language-Action Model Quantization with Execution-Aware Sensitivity}

\author{\IEEEauthorblockN{Xingyu Liu$^{1,3}$, Xinqi Chen$^2$, Yipu Zhang$^1$, Jiawei Liang$^1$, Zhaohui Chen$^2$, Jiang Xu$^4$, Wei Zhang$^{1}$}
\IEEEauthorblockA{$^1$\textit{The Hong Kong University of Science and Technology}, $^2$\textit{Peking University}\\
$^3$\textit{Damo Academy, Alibaba Group}, $^4$\textit{The Hong Kong University of Science and Technology (GZ)}}
}

% \and
% \and
% \and
% \and
% \and

% \IEEEoverridecommandlockouts
% \IEEEaftertitletext{\vspace{-14pt}} % 

\maketitle

\begin{abstract}
Post-training quantization (PTQ) offers a practical way to reduce the deployment cost of vision-language-action (VLA) models. When uniform low precision cannot preserve control fidelity, mixed-precision PTQ relies on sensitivity estimation to identify which layers should retain higher precision. Existing sensitivity criteria mainly measure internal numerical distortion or action-level deviation, overlooking how quantization perturbations propagate through robot execution and affect downstream task performance. Consequently, these criteria can yield precision allocations that substantially degrade performance, particularly when applied to the sensitive action generators. We identify the need for an intermediate perspective between action deviations and task outcomes that captures robot-dependent execution information. 
To this end, we propose Execution-Aware Sensitivity Estimation (EASE), guiding mixed-precision quantization of VLA action generators. EASE models how quantization-altered action commands translate into horizon-wide motion discrepancy and evaluates its execution significance under the robot's current configuration. Together, these components provide an execution-aware sensitivity signal for layer prioritization. Experiments across simulation benchmarks show that EASE improves average task success by \textbf{0.44}--\textbf{8.06} percentage points over the strongest evaluated external baseline. Real-robot experiments further demonstrate its effectiveness.

\end{abstract}

\section{Introduction}

Vision-Language-Action (VLA) models have emerged as a powerful paradigm for general-purpose robotic manipulation, unifying visual perception, language-conditioned reasoning, and action generation within a single policy~\cite{kimOpenVLAOpenSourceVisionLanguageAction2024,black$p_0$VisionLanguageActionFlow2024}. Their increasing model scale, however, introduces substantial memory and computational costs for deployment. Post-training quantization (PTQ) offers an attractive way to reduce these costs without retraining~\cite{PTQViT}.
VLA's action generation module is a particularly consequential quantization target because it directly produces the action commands used for robotic control. Recent studies expose low-bit fragility in this part of the policy: action generation modules are often protected~\cite{akbariActQuantSub4bitActionGuided2026}, selectively quantized~\cite{zhangQuantVLAScaleCalibratedPostTraining2026}, or require specialized quantization and calibration~\cite{wangOQVLARobustQuantization2026}.
When a uniform low-precision configuration does not meet the required control fidelity, mixed-precision PTQ provides an alternative by retaining higher precision for sensitive layers while quantizing less critical ones more aggressively~\cite{xuDAPTQDriftAwarePostTraining2026}. Reliable layer-wise quantization sensitivity estimation from representative inputs during calibration is therefore essential for precision allocation.

\begin{figure*}[t]
    \centering
    \includegraphics[width=\linewidth]{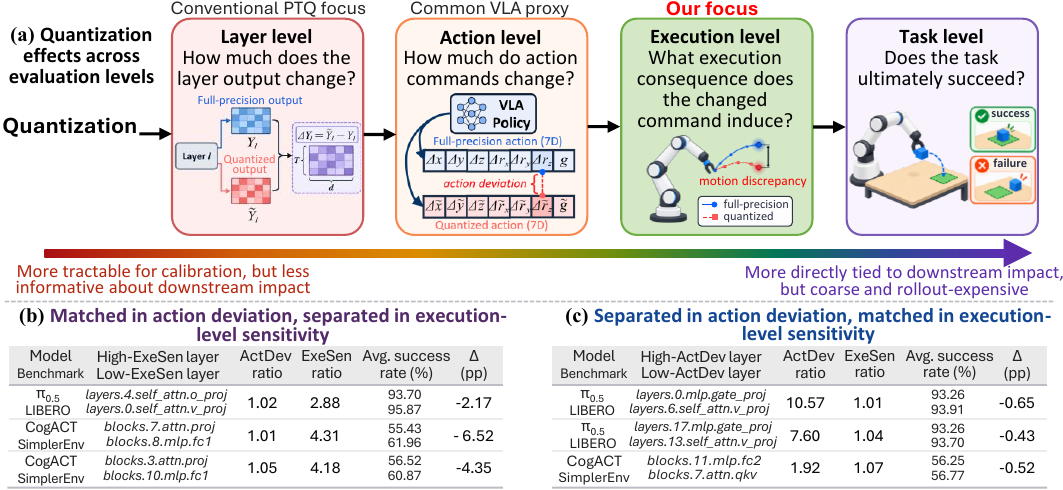}
    \vspace{-8pt}
    \caption{
    Motivation for execution-level quantization sensitivity.
    (a) Quantization effects can be assessed at different levels. We formulate the execution level as an intermediate sensitivity target between action and task levels, which is calibration-tractable and incorporates robot-dependent execution information.
    (b) Layers with similar action deviations exhibit different execution-level sensitivities, with higher-sensitivity layers yielding lower task success rates when quantized.
    (c) Conversely, layers with substantially different action deviations exhibit similar execution-level sensitivities and task success rates. 
    }
    \label{fig_introduction}
    \vspace{-9pt}
\end{figure*}

As illustrated in Fig.~\ref{fig_introduction}(a), quantization effects can be assessed at different levels. Conventional PTQ methods primarily focus on the \textit{layer level}, characterizing quantization effects through internal numerical fidelity, such as layer-wise reconstruction~\cite{frantar2023gptqaccurateposttrainingquantization} or activation statistics~\cite{xiao2024smoothquantaccurateefficientposttraining}. 
For VLA policies, however, layer-level fidelity cannot fully capture the consequences of quantization: numerical perturbations propagate beyond the model and can affect subsequent robot execution. Quantization sensitivity therefore needs to be \textbf{informative about downstream effects} on robot execution and task outcomes while remaining practical to estimate during calibration.

Accordingly, recent works have adopted \textit{action-level criteria}~\cite{xuQVLANotAll2026,akbariActQuantSub4bitActionGuided2026} as tractable proxies that assess how quantization affects action commands produced by the VLA policy (Fig.~\ref{fig_introduction}). However, action deviations alone do not fully characterize 
how quantization-induced changes in action commands affect
robot execution.
The ultimate measure of downstream impact is \textit{task-level outcome} (Fig.~\ref{fig_introduction}), but this signal is expensive to obtain during calibration as it requires closed-loop rollouts~\cite{xuDAPTQDriftAwarePostTraining2026}. 
Together, these limitations reveal a gap between action and task levels: \textit{existing criteria lack an intermediate, calibration-tractable sensitivity target that captures how quantization-induced action deviations affect robot execution}.

To address this gap, we formulate the \textit{\textbf{execution level}} as an intermediate sensitivity target between the action and task levels, incorporating robot-dependent execution information absent from action deviations alone.
To empirically motivate this execution-level perspective, we present a few examples from a large set of matched layer pairs identified in the action generators of $\pi_{0.5}$~\cite{intelligence$p_05$VisionLanguageActionModel2025} and CogACT~\cite{li2024cogactfoundationalvisionlanguageactionmodel}, evaluating task success by quantizing one layer at a time with all other layers' precision fixed.
In Fig.~\ref{fig_introduction}(b), layers with nearly identical action deviations (ratios of 1.01--1.05) exhibit execution-level sensitivity ratios of 2.88--4.31, measured using the criterion of Eq.~\eqref{eq:attribution}. Quantizing the higher-sensitivity layer reduces success by 2.17--6.52 percentage points relative to its counterpart. Conversely, pairs in Fig.~\ref{fig_introduction}(c) exhibit action-deviation ratios of 1.92--10.57 but similar execution-level sensitivities (up to 1.07), with success-rate differences of only 0.43--0.65 percentage points.
These observations suggest that action deviation alone does not fully characterize downstream quantization effects, whereas execution-level sensitivity provides an assessment more consistent with the observed task-success patterns.

Two considerations help explain why action- and execution-level assessments can diverge. 
First, action deviation measures numerical changes in action commands, but the resulting motion discrepancy depends on how these commands compose across successive execution steps.
Second, this discrepancy needs to be evaluated according to the robot’s current configuration, because motion discrepancies of comparable magnitude can have different execution significance depending on the operational-space inertia and motion direction~\cite{operationalspaceformulation,khurana2024motion,park2026inertia}. 
Together, these considerations clarify what an execution-level sensitivity criterion should capture. 

\begin{figure}[t]
    \centering
    \includegraphics[width=\linewidth]{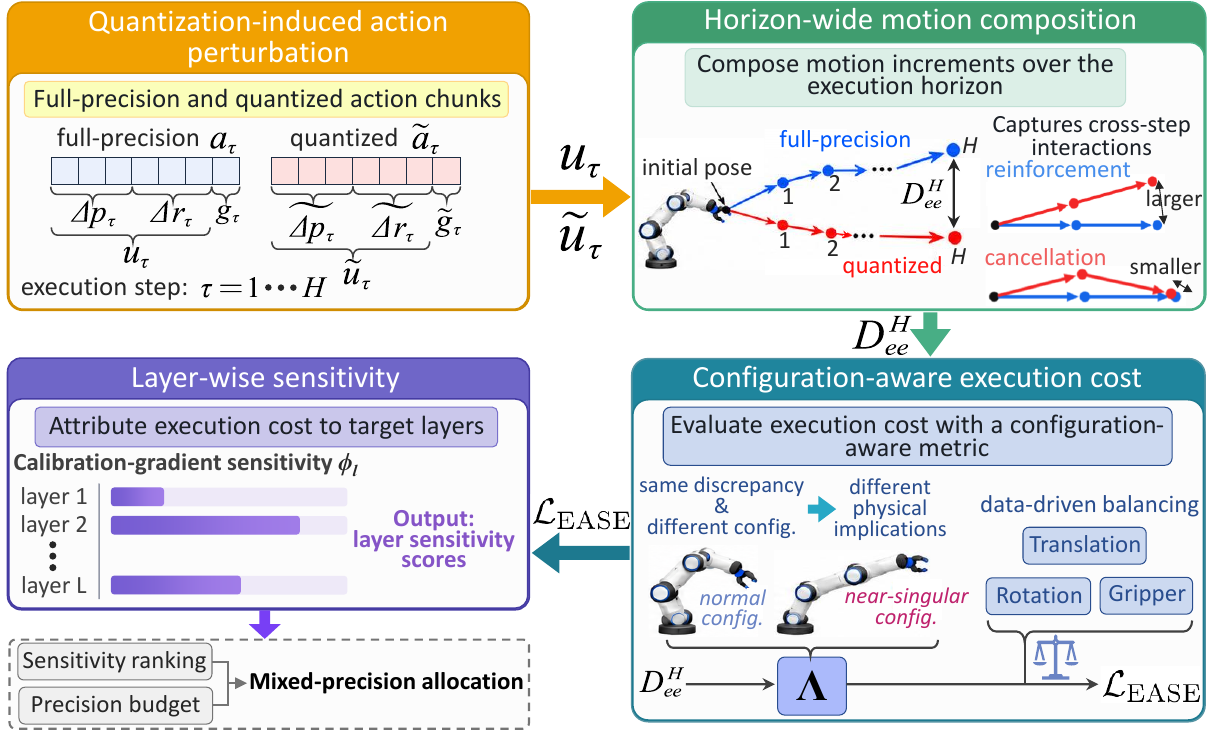}
    \vspace{-12pt}
    \caption{
    Overview of EASE flow. First, quantization perturbs action chunks. Next, quantized and full-precision arm commands are composed over the execution horizon to obtain the motion discrepancy. Execution cost is then evaluated through a configuration-aware metric and data-driven component balancing. Finally, calibration gradients yield layer-wise sensitivity scores.
    }
    \label{fig_EASE_flow}
    % \vspace{-2pt}
\end{figure}

Accordingly, we develop Execution-Aware Sensitivity Estimation (\textbf{EASE}) to guide mixed-precision quantization of VLA action generators (Fig.~\ref{fig_EASE_flow}).
EASE first translates quantization-induced action deviations into horizon-wide end-effector motion discrepancies through ordered motion composition. 
It then evaluates the configuration-dependent execution significance of these discrepancies using an operational-space inertial metric. 
We further apply data-driven balancing for heterogeneous action components and convert the execution-level objective into layer-wise sensitivity through gradient-based attribution. In this way, EASE incorporates robot-dependent execution information into sensitivity estimation without requiring task-level rollouts. Our contributions are threefold:

\begin{itemize}
    \item 
    We identify a gap between action-level sensitivity and task-level outcomes, and formulate the execution level as an intermediate sensitivity target for VLA PTQ that incorporates robot-dependent execution information. 
    \item 
    We develop EASE to instantiate this target via horizon-wide motion composition and a configuration-dependent operational-space inertial metric, together with component balancing and gradient-based layer attribution.
    \item We evaluate EASE across simulation benchmarks and real-robot tasks, demonstrating improved success rates under EASE-guided mixed-precision quantization compared with existing sensitivity-based allocation strategies.
\end{itemize}

\section{Related Work}
\label{sec:related}

\textbf{Post-Training Quantization.}
For PTQ of large language models, GPTQ~\cite{frantar2023gptqaccurateposttrainingquantization} minimizes layer-wise reconstruction error using approximate second-order information, AWQ~\cite{lin2023awq} identifies salient weight channels from activation statistics, and SmoothQuant~\cite{xiao2024smoothquantaccurateefficientposttraining} mitigates activation outliers through equivalent scaling. For VLA policies, 
QVLA and ActQuant explore mixed-precision backbone compression at channel and tensor granularities, respectively~\cite{xuQVLANotAll2026,akbariActQuantSub4bitActionGuided2026}. QuantVLA selectively quantizes the language backbone and action head~\cite{zhangQuantVLAScaleCalibratedPostTraining2026}, whereas HoloQ-VLA combines composite rotation and denoising-step activation scaling to quantize both the backbone and action generator at uniform W4A4~\cite{wangOQVLARobustQuantization2026}. These studies highlight the sensitivity of action generation modules to low-bit quantization and address this fragility through selective precision preservation or specialized procedures. When mixed precision is used to preserve control fidelity, reliable sensitivity estimation becomes critical for determining which layers should retain higher precision~\cite{xuDAPTQDriftAwarePostTraining2026}.

\textbf{Sensitivity Estimation for VLA PTQ.}
To guide precision allocation, VLA-specific methods explore sensitivity signals beyond model-internal numerical fidelity. DyQ-VLA uses online proxies for time-varying sensitivity to switch precision during manipulation~\cite{zhengDyQVLATemporalDynamicAwareQuantization2026}, whereas our work estimates sensitivity during calibration for a fixed mixed-precision allocation. These approaches address complementary dimensions of precision allocation. 
For precision allocation across model components, Mix-QVLA scores layers by assessing whether quantization preserves task evidence supporting full-precision policy decisions and accounts for its variation along the trajectory~\cite{ranjanMixQVLATaskEvidenceAwareMixedPrecision2026}. QVLA and ActQuant characterize action-level sensitivity through action deviation and action relevance to prioritize channels and tensors~\cite{xuQVLANotAll2026,akbariActQuantSub4bitActionGuided2026}.
However, these signals do not fully characterize downstream effects on robot execution (Fig.~\ref{fig_introduction}(b), (c)). DA-PTQ derives drift-aware component weights from a virtual planar serial chain~\cite{xuDAPTQDriftAwarePostTraining2026}. Such component-wise weighting does not explicitly model how perturbations combine or cancel during robot motion, nor how consequential the resulting discrepancy is under the current configuration. EASE formulates sensitivity at the execution level by evaluating both the horizon-wide motion discrepancy and its configuration-dependent execution significance.

\section{Methodology} \label{sec_3}

\subsection{From Action Deviation to Motion Discrepancy} \label{sec_3_1}

Quantization perturbs the action chunk predicted by a VLA policy. In receding-horizon execution, only the first $H$ commands in the action chunk are executed before the next policy inference. Since commands within this horizon form a temporally ordered sequence, we characterize their joint effect through a horizon-wide end-effector motion discrepancy.

Let $A_{\mathrm{FP}}$$=$$\{a_\tau\}_{\tau=1}^{H}$ and $A_{\mathrm Q}$$=$$\{\tilde a_\tau\}_{\tau=1}^{H}$ denote the full-precision and quantized command sequences, where $\tau$ indexes the execution step within the horizon. 
Each command comprises a Cartesian arm command $u_\tau$ and a scalar gripper command $g_\tau$: $a_\tau$$=$$(u_\tau,g_\tau)$ and $\tilde a_\tau$$=$$(\tilde u_\tau,\tilde g_\tau)$.
The arm commands are $u_\tau$$=$$(\Delta p_\tau,\Delta r_\tau)\in\mathbb R^6$ and $\tilde u_\tau$$=$$(\widetilde{\Delta p}_\tau,\widetilde{\Delta r}_\tau)$, where $\Delta p_\tau,\Delta r_\tau$$\in$$\mathbb R^3$ are end-effector translation and rotation increments, respectively, and tildes denote their quantized counterparts. 
Under the small-increment assumption of the controller-level pose update, we interpret each arm command as a twist describing an incremental end-effector motion.

To evaluate the motion produced by the command sequence, we first convert each arm command into a rigid-body transformation that can be composed across execution steps. The hat operator maps the six-dimensional twist to a matrix in $\mathfrak{se}(3)$, the Lie algebra of infinitesimal rigid-body motions~\cite{barfoot2017state}. To obtain the corresponding motion increment in transformation form, we then apply the matrix exponential, yielding $e^{\hat u_\tau}\in SE(3)$. Here, $SE(3)$ is the group of three-dimensional rigid-body transformations, which jointly represent rotation and translation~\cite{murray1994mathematical}. Multiplying these transformations in execution order gives the resulting motion over the horizon.

We express all increments in a common fixed reference frame and compose them by left multiplication~\cite{solaMicroLieTheory2018} to obtain the composed full-precision and quantized transformations $T_{\mathrm{FP}}^H$ and $T_{\mathrm Q}^H$. Their relative transformation $T_{\mathrm Q}^H(T_{\mathrm{FP}}^H)^{-1}$ describes the motion difference induced by quantization. We then use the logarithmic map and the inverse hat operator to define the resulting end-effector motion discrepancy $D_{\mathrm{ee}}^H$ as a six-dimensional vector:
\begin{equation}
\begin{gathered}
T_{\mathrm{FP}}^H
    = e^{\hat u_H}\cdots e^{\hat u_1},
\qquad
T_{\mathrm Q}^H
    = e^{\widehat{\tilde u}_H}
      \cdots e^{\widehat{\tilde u}_1},\\
D_{\mathrm{ee}}^H
    = \left[
       \log\!\left(
       T_{\mathrm Q}^H(T_{\mathrm{FP}}^H)^{-1}
       \right)\right]^\vee.
\end{gathered}
\label{eq:motion}
\end{equation}
$\log$ maps the relative transformation to $\mathfrak{se}(3)$, and $(\cdot)^\vee$ converts matrices into twist vectors in translation--rotation order.
By evaluating the motion increments jointly over the horizon, $D_{\mathrm{ee}}^H$ captures how perturbations accumulate through reinforcement or partial cancellation (Fig.~\ref{fig_EASE_flow})~\cite{solaMicroLieTheory2018}. In contrast, a step-wise formulation evaluates each step independently and sums the resulting scalar costs. This aggregation discards directional and order-dependent relations among perturbations and generally cannot recover the discrepancy of the composed motion. The \textit{StepWise} ablation examines this distinction (Sec.~\ref{sec_4_2}).

\subsection{Configuration-Aware Execution Cost} \label{sec_3_2} 

The motion discrepancy $D_{\mathrm{ee}}^H$ describes the geometric difference between the full-precision and quantized end-effector motions. To evaluate its significance for robot execution, we need to formulate a scalar cost from this discrepancy. 
A simple scalarization is the squared Euclidean norm $\|D_{\mathrm{ee}}^H\|_2^2$. However, it combines translation and rotation using their numerical magnitudes despite different physical units and meanings. 

The squared Euclidean norm also measures only geometric magnitude, without accounting for robot-dependent execution effects. As illustrated by the normal and near-singular configurations in Fig.~\ref{fig_EASE_flow}, the same discrepancy can have different execution significance depending on the current robot configuration and its direction in operational space~\cite{RBDAlgorithms}. An execution cost should therefore account for these configuration and directional effects rather than geometric magnitude alone.

\subsubsection{Energy-Grounded Operational-Space Metric} \label{sec_3_2_1}
We construct the execution cost using the robot's operational-space inertia, which characterizes the configuration-dependent apparent inertia at the end effector~\cite{operationalspaceformulation}. 
Configuration-dependent inertia helps explain the execution impact of motion perturbations and has been shown to influence physical interaction outcomes and manipulation performance~\cite{khurana2024motion,park2026inertia}.

For a robot configuration $q$, let $M(q)$ denote the joint-space inertia matrix~\cite{liuDRACOCodesignDSPEfficient2025a} and $J(q)$ the end-effector Jacobian~\cite{RBDAlgorithms}. The Jacobian uses the same reference frame and twist ordering as $D_{\mathrm{ee}}^H$. Using these quantities, we define a damped operational-space inertia metric for numerical stability:
\begin{equation}
\Lambda_\mu(q)=\left[J(q)M(q)^{-1}J(q)^\top+D_\mu\right]^{-1},
\label{eq:inertia}
\end{equation}
where $D_\mu$ is a small positive-definite damping matrix. For each calibration chunk, $\Lambda_\mu(q)$ is evaluated at the horizon-start configuration $q$ and kept fixed over the horizon.

To map translational and rotational motion components to a common physically meaningful scalar, our key idea is to construct the execution cost using an operational-space kinetic-energy form, $E(v)=\frac{1}{2}v^\top\Lambda_\mu(q)v$, where $v$ is a generic end-effector twist velocity containing both translational and rotational components. Through the translational, rotational, and coupling blocks of $\Lambda_\mu(q)$, this quadratic form combines these components into a single scalar in kinetic-energy form while accounting for the robot configuration.

To evaluate the impact of motion discrepancy using this form, we obtain an equivalent error twist velocity $v_{\mathrm{err}}=D_{\mathrm{ee}}^H/(H\Delta t)$, where $\Delta t$ is the execution-step duration. This expresses the motion discrepancy on a per-unit-time basis. Substituting $v_{\mathrm{err}}$ into the kinetic-energy form gives:
\begin{equation}
E(v_{\mathrm{err}})=\frac{1}{2(H\Delta t)^2}(D_{\mathrm{ee}}^H)^\top\Lambda_\mu(q)D_{\mathrm{ee}}^H.
\end{equation}
Since the factor $1/[2(H\Delta t)^2]$ is constant, we define the end-effector execution cost as:
\begin{equation}
\mathcal C_{\mathrm{ee}}=(D_{\mathrm{ee}}^H)^\top\Lambda_\mu(q)D_{\mathrm{ee}}^H.
\label{eq:arm_execution_cost}
\end{equation}
Physically, under comparable motion profiles, producing or correcting the same end-effector displacement requires a greater inertial task-space wrench along directions with larger apparent inertia~\cite{operationalspaceformulation}. Our cost captures this physical property through the quadratic form induced by $\Lambda_\mu(q)$, assigning larger penalties to motion discrepancies along such directions. Since $\Lambda_\mu(q)$ varies with the robot configuration, $\mathcal C_{\mathrm{ee}}$ captures the configuration-dependent execution significance of the same geometric discrepancy, making it configuration-aware.

\begin{table*}[t]
\centering
\caption{Task success rates (\%) at BF16 retention settings (MLP/Attn., in \%). Superscripts on Avg. report SDs from separate runs. $\Delta$ is Avg. minus EASE (pp). Best scores are bold, including ties; the last three rows are EASE ablations.}
\label{tab:main_results}
\vspace{-5pt}
\begingroup
\scriptsize
\renewcommand{\arraystretch}{1.04}
\newcommand{\avgrsd}[2]{#1\textsuperscript{\normalfont[#2]}}
\setlength{\tabcolsep}{0.8pt}
\begin{tabular}{l*{3}{*{4}{c}Ac}Ac}
\toprule
\multicolumn{21}{l}{\textbf{LIBERO / $\pi_{0.5}$}} \\
\textbf{MLP/Attn.} & \multicolumn{6}{c}{\textbf{10/30}} & \multicolumn{6}{c}{\textbf{60/50}} & \multicolumn{6}{c}{\textbf{10/50}} & \multicolumn{2}{c}{\textbf{30/50}} \\
\cmidrule(lr){2-7}\cmidrule(lr){8-13}\cmidrule(lr){14-19}\cmidrule(lr){20-21}
\textbf{Method} & \textbf{Obj.} & \textbf{Spatial} & \textbf{Goal} & \textbf{Long} & \textbf{Avg.} & $\Delta$ & \textbf{Obj.} & \textbf{Spatial} & \textbf{Goal} & \textbf{Long} & \textbf{Avg.} & $\Delta$ & \textbf{Obj.} & \textbf{Spatial} & \textbf{Goal} & \textbf{Long} & \textbf{Avg.} & $\Delta$ & \textbf{Avg.} & $\Delta$ \\
\midrule
\rowcolor{EASEgray}
\textbf{EASE (Ours)} & \textbf{95.17} & \textbf{98.13} & \textbf{93.75} & \textbf{86.25} & \avgrsd{\textbf{93.33}}{0.69} & 0.00 & \textbf{97.84} & \textbf{98.38} & \textbf{96.72} & \textbf{90.00} & \avgrsd{\textbf{95.74}}{0.43} & 0.00 & \textbf{94.50} & \textbf{98.10} & \textbf{96.09} & \textbf{87.83} & \avgrsd{\textbf{94.13}}{0.39} & 0.00 & \avgrsd{\textbf{95.22}}{0.60} & 0.00 \\
DA-PTQ & 91.78 & 97.68 & 92.54 & 71.88 & \avgrsd{88.47}{0.48} & -4.86 & 96.66 & 98.10 & 96.56 & 86.44 & \avgrsd{94.44}{0.31} & -1.30 & 91.96 & 97.07 & 92.28 & 71.30 & \avgrsd{88.15}{0.35} & -5.98 & \avgrsd{93.64}{0.54} & -1.58 \\
Action-MSE & 92.09 & 97.09 & 92.17 & 71.74 & \avgrsd{88.27}{0.51} & -5.06 & 97.12 & 98.13 & 96.70 & 87.55 & \avgrsd{94.88}{0.34} & -0.86 & 91.09 & 97.61 & 92.07 & 75.33 & \avgrsd{89.03}{0.62} & -5.10 & \avgrsd{93.81}{0.35} & -1.41 \\
QVLA & \textbf{95.17} & 97.98 & 89.88 & 83.15 & \avgrsd{91.55}{0.65} & -1.78 & 97.17 & 98.32 & 95.49 & 87.23 & \avgrsd{94.55}{0.42} & -1.19 & 94.42 & 97.83 & 90.65 & 84.20 & \avgrsd{91.78}{0.32} & -2.35 & \avgrsd{93.73}{0.47} & -1.49 \\
Layer-nMSE & 82.83 & 96.61 & 84.87 & 75.09 & \avgrsd{84.85}{0.48} & -8.48 & 96.20 & 98.37 & 96.14 & 87.28 & \avgrsd{94.50}{0.55} & -1.24 & 81.63 & 96.63 & 86.30 & 76.30 & \avgrsd{85.22}{0.47} & -8.91 & \avgrsd{85.40}{0.48} & -9.82 \\
W-Outlier & 93.42 & 96.80 & 92.52 & 85.40 & \avgrsd{92.04}{0.34} & -1.29 & \textbf{97.84} & 97.56 & 95.79 & 89.99 & \avgrsd{95.30}{0.48} & -0.44 & 94.02 & 96.63 & 93.15 & 85.22 & \avgrsd{92.26}{0.37} & -1.87 & \avgrsd{92.71}{0.36} & -2.51 \\
StepDrift & 92.35 & 97.04 & 92.65 & 83.22 & \avgrsd{91.32}{0.60} & -2.01 & 95.26 & 97.87 & 94.87 & 86.22 & \avgrsd{93.56}{0.52} & -2.18 & 92.28 & 95.98 & 92.28 & 82.50 & \avgrsd{90.76}{0.59} & -3.37 & \avgrsd{92.11}{0.43} & -3.11 \\
\midrule
StepWise & 93.91 & 98.07 & 92.83 & 85.37 & \avgrsd{92.55}{0.55} & -0.78 & 97.15 & 98.16 & 96.28 & 87.73 & \avgrsd{94.83}{0.41} & -0.91 & \textbf{94.50} & 97.98 & 93.88 & 87.76 & \avgrsd{93.53}{0.26} & -0.60 & \avgrsd{94.54}{0.33} & -0.68 \\
w/o config-aware & 93.48 & 97.72 & 93.37 & 85.54 & \avgrsd{92.53}{0.36} & -0.80 & 97.77 & 98.26 & 96.47 & 88.80 & \avgrsd{95.33}{0.41} & -0.41 & \textbf{94.50} & 97.98 & 94.01 & 87.76 & \avgrsd{93.56}{0.53} & -0.57 & \avgrsd{94.84}{0.48} & -0.38 \\
w/o balancing & 93.51 & 96.81 & 93.26 & 86.07 & \avgrsd{92.41}{0.46} & -0.92 & 97.01 & 97.96 & 96.52 & 86.58 & \avgrsd{94.52}{0.43} & -1.22 & 94.08 & 96.39 & 93.51 & 86.74 & \avgrsd{92.68}{0.39} & -1.45 & \avgrsd{92.44}{0.61} & -2.78 \\
\bottomrule
\end{tabular}
\par\vspace{2pt}
\setlength{\tabcolsep}{0.35pt}
\begin{tabular}{l*{2}{*{4}{c}Ac}*{4}{Ac}}
\toprule
\multicolumn{21}{l}{\textbf{SimplerEnv / CogACT}} \\
\textbf{MLP/Attn.} & \multicolumn{6}{c}{\textbf{10/30}} & \multicolumn{6}{c}{\textbf{60/50}} & \multicolumn{2}{c}{\textbf{30/30}} & \multicolumn{2}{c}{\textbf{30/60}} & \multicolumn{2}{c}{\textbf{60/30}} & \multicolumn{2}{c}{\textbf{60/60}} \\
\cmidrule(lr){2-7}\cmidrule(lr){8-13}\cmidrule(lr){14-15}\cmidrule(lr){16-17}\cmidrule(lr){18-19}\cmidrule(lr){20-21}
\textbf{Method} & \textbf{Carrot} & \textbf{Eggpl.} & \textbf{Spoon} & \textbf{Stack} & \textbf{Avg.} & $\Delta$ & \textbf{Carrot} & \textbf{Eggpl.} & \textbf{Spoon} & \textbf{Stack} & \textbf{Avg.} & $\Delta$ & \textbf{Avg.} & $\Delta$ & \textbf{Avg.} & $\Delta$ & \textbf{Avg.} & $\Delta$ & \textbf{Avg.} & $\Delta$ \\
\midrule
\rowcolor{EASEgray}
\textbf{EASE (Ours)} & \textbf{66.67} & \textbf{62.50} & \textbf{82.61} & \textbf{51.72} & \avgrsd{\textbf{65.88}}{4.07} & 0.00 & \textbf{63.41} & \textbf{70.65} & \textbf{80.43} & \textbf{49.02} & \avgrsd{\textbf{65.88}}{3.19} & 0.00 & \avgrsd{\textbf{67.24}}{2.60} & 0.00 & \avgrsd{\textbf{67.12}}{2.95} & 0.00 & \avgrsd{\textbf{68.54}}{3.53} & 0.00 & \avgrsd{\textbf{68.60}}{4.12} & 0.00 \\
DA-PTQ & 54.78 & 61.36 & 76.56 & 46.09 & \avgrsd{59.70}{3.64} & -6.18 & 55.43 & 64.95 & 76.32 & 40.48 & \avgrsd{59.30}{4.07} & -6.58 & \avgrsd{59.19}{3.03} & -8.05 & \avgrsd{59.50}{3.15} & -7.62 & \avgrsd{60.48}{3.15} & -8.06 & \avgrsd{57.67}{3.88} & -10.93 \\
Action-MSE & 54.35 & \textbf{62.50} & 74.64 & 44.20 & \avgrsd{58.92}{2.03} & -6.96 & 56.52 & 68.48 & 73.91 & 40.91 & \avgrsd{59.96}{4.25} & -5.92 & \avgrsd{56.52}{2.98} & -10.72 & \avgrsd{59.97}{3.30} & -7.15 & \avgrsd{58.80}{3.93} & -9.74 & \avgrsd{59.68}{4.12} & -8.92 \\
QVLA & 56.52 & 58.54 & 73.04 & \textbf{51.72} & \avgrsd{59.96}{2.26} & -5.92 & 53.14 & 59.42 & 73.91 & 41.67 & \avgrsd{57.04}{2.51} & -8.84 & \avgrsd{57.39}{2.92} & -9.85 & \avgrsd{55.44}{4.25} & -11.68 & \avgrsd{58.70}{3.37} & -9.84 & \avgrsd{58.66}{2.95} & -9.94 \\
Layer-nMSE & \textbf{66.67} & 52.17 & 71.88 & 44.90 & \avgrsd{58.91}{2.68} & -6.97 & 43.48 & 65.22 & 73.91 & 40.00 & \avgrsd{55.65}{4.20} & -10.23 & \avgrsd{62.29}{3.58} & -4.95 & \avgrsd{59.30}{3.97} & -7.82 & \avgrsd{54.35}{3.65} & -14.19 & \avgrsd{58.70}{2.92} & -9.90 \\
W-Outlier & 56.92 & 31.52 & 72.41 & 48.28 & \avgrsd{52.28}{3.97} & -13.60 & 62.28 & 42.75 & 76.79 & \textbf{49.02} & \avgrsd{57.71}{3.74} & -8.17 & \avgrsd{57.49}{4.23} & -9.75 & \avgrsd{55.02}{2.53} & -12.10 & \avgrsd{55.24}{3.80} & -13.30 & \avgrsd{54.04}{2.21} & -14.56 \\
StepDrift & 59.57 & 42.61 & 74.42 & 51.19 & \avgrsd{56.95}{2.91} & -8.93 & \textbf{63.41} & 58.70 & 69.70 & 41.67 & \avgrsd{58.37}{3.34} & -7.51 & \avgrsd{59.52}{2.95} & -7.72 & \avgrsd{58.87}{2.49} & -8.25 & \avgrsd{57.70}{3.04} & -10.84 & \avgrsd{62.61}{2.49} & -5.99 \\
\midrule
StepWise & 56.52 & 56.52 & \textbf{82.61} & 39.13 & \avgrsd{58.70}{2.92} & -7.18 & 50.00 & 65.22 & 76.09 & 41.30 & \avgrsd{58.15}{3.53} & -7.73 & \avgrsd{54.89}{2.98} & -12.35 & \avgrsd{54.35}{2.51} & -12.77 & \avgrsd{56.25}{3.93} & -12.29 & \avgrsd{59.57}{3.97} & -9.03 \\
w/o config-aware & 56.52 & 58.54 & \textbf{82.61} & 44.09 & \avgrsd{60.44}{4.16} & -5.44 & 43.48 & 63.04 & 76.09 & 34.78 & \avgrsd{54.35}{3.19} & -11.53 & \avgrsd{54.89}{2.60} & -12.35 & \avgrsd{54.35}{3.08} & -12.77 & \avgrsd{58.93}{3.67} & -9.61 & \avgrsd{57.61}{4.25} & -10.99 \\
w/o balancing & 54.35 & \textbf{62.50} & 74.64 & 44.20 & \avgrsd{58.92}{4.20} & -6.96 & 56.52 & 68.48 & 73.91 & 40.91 & \avgrsd{59.96}{3.74} & -5.92 & \avgrsd{58.76}{2.60} & -8.48 & \avgrsd{56.30}{3.67} & -10.82 & \avgrsd{61.96}{3.08} & -6.58 & \avgrsd{56.35}{5.02} & -12.25 \\
\bottomrule
\end{tabular}
\endgroup
\vspace{-5pt}
\end{table*}

\subsubsection{Data-Driven Balancing of Heterogeneous Action Components} \label{sec_3_2_2}

The cost $\mathcal C_{\mathrm{ee}}$ provides a physically grounded metric for the six-dimensional arm-motion discrepancy. However, the complete VLA action representation contains heterogeneous translational, rotational, and gripper components with different parameterizations and numerical scales. 
Although $\mathcal C_{\mathrm{ee}}$ places translational and rotational motion on a common energy scale, these differences can lead to disproportionate component contributions when estimating layer-wise sensitivity from gradients of the execution-level objective. This motivates balancing the contributions of the action components.

Existing methods~\cite{xuDAPTQDriftAwarePostTraining2026} use predefined component weights based on structural relationships among action dimensions. These weights provide useful priors but do not adapt to the gradient scales observed during calibration. We therefore derive data-driven balancing coefficients from calibration gradients. Let $G_t$, $G_r$, and $G_g$ denote the average calibration gradient norms associated with the translational, rotational, and gripper components before balancing. Using translation as the reference, we set
\begin{equation}
\lambda_r=\frac{G_t}{G_r+\epsilon},\qquad \lambda_g=\frac{G_t}{G_g+\epsilon},
\label{eq:balance}
\end{equation}
where $\epsilon > 0$ ensures numerical stability. $\lambda_r$ and $\lambda_g$ adjust rotational and gripper contributions to compensate for their different gradient scales. Combining the configuration-aware cost with heterogeneous component balancing gives the execution-level objective:
\begin{equation}
\mathcal L_{\mathrm{EASE}}=\mathcal C_{\mathrm{ee}}^{\mathrm{bal}}+\lambda_g\sum_{\tau=1}^{H}(\tilde g_\tau-g_\tau)^2.
\label{eq:EASE}
\end{equation}
$\tilde g_\tau-g_\tau$ is the quantization-induced gripper command deviation. The balanced end-effector execution cost is defined as:
\begin{equation}
\begin{gathered}
\mathcal C_{\mathrm{ee}}^{\mathrm{bal}}=(S_{\mathrm{tr}}D_{\mathrm{ee}}^H)^\top\Lambda_\mu(q)(S_{\mathrm{tr}}D_{\mathrm{ee}}^H),\\
S_{\mathrm{tr}}=\operatorname{diag}(1,1,1,\sqrt{\lambda_r},\sqrt{\lambda_r},\sqrt{\lambda_r}).
\end{gathered}
\end{equation}
These mechanisms serve complementary roles: $\Lambda_\mu(q)$ provides a configuration-aware physical metric, while the balancing coefficients reduce the tendency of any action subspace to dominate the objective merely because of its gradient scale.

\subsection{From Execution Cost to Layer-wise Sensitivity} \label{sec_3_3} 

We use the execution-level objective $\mathcal L_{\mathrm{EASE}}$ to estimate layer-wise quantization sensitivity through gradient-based attribution. We compare the full-precision action generator with a copy in which all layers considered for quantization receive weight-only W4 perturbations. Both copies reconstruct action chunks with identical conditioning, noisy input, and sampled timestep. Inspired by the layer attribution used in DA-PTQ~\cite{xuDAPTQDriftAwarePostTraining2026}, we compute gradients directly with respect to the weights in the perturbed copy and define the sensitivity score of a target layer $l$ with weights $W_l$ as:
\begin{equation}
\phi_l=\frac{1}{N}\sum_{i=1}^{N}\frac{1}{|W_l|}\left\|\frac{\partial\mathcal L_{\mathrm{EASE}}^{(i)}}{\partial W_l}\right\|_1,
\label{eq:attribution}
\end{equation}
where $N$ is the number of calibration samples and $|W_l|$ is the total number of weight parameters in layer $l$. Layers with larger $\phi_l$ have higher estimated sensitivity and are therefore prioritized for higher precision. We use this ranking to construct the mixed-precision configurations in Sec.~\ref{sec_4}.

\section{Experiments} \label{sec_4}
\subsection{Experimental Setup}

\textbf{Models and Benchmarks.} We evaluate EASE on two VLA models: $\pi_{0.5}$~\cite{intelligence$p_05$VisionLanguageActionModel2025} and CogACT~\cite{li2024cogactfoundationalvisionlanguageactionmodel}. For $\pi_{0.5}$, we follow prior studies~\cite{wangOQVLARobustQuantization2026,zhangQuantVLAScaleCalibratedPostTraining2026} and evaluate on LIBERO~\cite{liu2023liberobenchmarkingknowledgetransfer}. For CogACT, we use SimplerEnv~\cite{li2024evaluatingrealworldrobotmanipulation}, following DA-PTQ~\cite{xuDAPTQDriftAwarePostTraining2026}. 

\textbf{Quantization Setting.} Following recent studies~\cite{zhengDyQVLATemporalDynamicAwareQuantization2026,ranjanMixQVLATaskEvidenceAwareMixedPrecision2026,zhangQuantVLAScaleCalibratedPostTraining2026}, we use W4A4 for low-precision layers in the action generation modules. For each model, the backbone uses a DA-PTQ-based quantization configuration~\cite{xuDAPTQDriftAwarePostTraining2026} that is identical across all compared methods. This controlled setup allows us to assess how the choice of action-module sensitivity criterion affects task-level performance.

Following prior work~\cite{wangOQVLARobustQuantization2026}, we consider linear layers within the action generation module’s attention and MLP blocks as quantization candidates. In the main comparison, we rank attention and MLP layers separately according to their sensitivity scores, retain the top-ranked layers in BF16 at fixed ratios, and quantize the remaining layers to W4A4, following a retention strategy adapted from DA-PTQ~\cite{xuDAPTQDriftAwarePostTraining2026}. The calibration set, candidate layers, MLP/attention retention ratios, and allocation rule are identical across all criteria. 

\textbf{Calibration and Evaluation.} For each model, we use $N=512$ calibration action chunks with execution horizon $H=8$. For $\pi_{0.5}$, we select these chunks from 2,000 LIBERO candidates, with 500 from each suite, using instruction-prefix grouping and MiniBatch K-means clustering of normalized joint configurations and end-effector positions. For CogACT, we use BridgeData V2~\cite{walke2023bridgedata} demonstrations with semantic grouping and kinematic coverage, following DA-PTQ~\cite{xuDAPTQDriftAwarePostTraining2026}. Each configuration is evaluated with 10 seeds. For $\pi_{0.5}$, we run 1,000 episodes per seed per suite; for CogACT, we run 1,000 episodes per seed per task. We measure calibration and inference costs on NVIDIA RTX 4090 D GPUs.

\textbf{Baselines.} 
We compare EASE with methods from prior VLA quantization and PTQ studies.

Action-level baselines include \textit{Action-MSE} and a layer-wise adaptation of \textit{QVLA}~\cite{xuQVLANotAll2026}. The former uses unweighted action-chunk deviation, $\mathcal L_{\mathrm{MSE}}=\|A_{\mathrm Q}-A_{\mathrm{FP}}\|_F^2$, as a differentiable objective, replacing $\mathcal L_{\mathrm{EASE}}$ in Eq.~\eqref{eq:attribution} to obtain layer-wise sensitivity scores. The latter measures the final action-chunk deviation when each candidate layer is quantized individually:
\begin{equation}
\phi_l^{\mathrm{QVLA}}=\frac{1}{NHd_a}\sum_{i=1}^{N}\|A_{i,l}^{\mathrm Q}-A_i^{\mathrm{FP}}\|_F^2,
\label{eq:qvla_baseline}
\end{equation}
where $d_a=7$, $A_i^{\mathrm{FP}}$ is the decoded full-precision action chunk, and $A_{i,l}^{\mathrm Q}$ is obtained with only layer $l$ quantized to W4A4. We directly rank layers by this score without gradient attribution. 

The drift-aware sensitivity criterion from \textit{DA-PTQ}~\cite{xuDAPTQDriftAwarePostTraining2026} is also included, which accounts for the kinematic drift induced by action perturbations.

We further consider three layer-wise sensitivity proxies motivated by prior PTQ studies: \textit{Layer-nMSE}, \textit{W-Outlier}, and \textit{StepDrift}. \textit{Layer-nMSE} measures normalized layer-output reconstruction error, drawing on reconstruction-based PTQ~\cite{frantar2023gptqaccurateposttrainingquantization}. \textit{W-Outlier} characterizes extreme values in weight distributions, which can induce large quantization errors~\cite{dettmers2023spqrsparsequantizedrepresentationnearlossless}. \textit{StepDrift} measures activation variation across denoising steps, motivated by timestep-dependent distribution changes in diffusion-model quantization~\cite{chen2024qditaccurateposttrainingquantization,li2023qdiffusionquantizingdiffusionmodels}. Their layer scores are:
\begin{equation}
\begin{gathered}
\phi_l^{\mathrm{nMSE}} =\mathbb E_x\!\left[\frac{\|Y_l^{\mathrm Q}(x)-Y_l^{\mathrm{FP}}(x)\|_F^2}{\|Y_l^{\mathrm{FP}}(x)\|_F^2+\epsilon}\right],\\
\phi_l^{\mathrm W} =\frac{q_{99.9}(|W_l|)}{\operatorname{RMS}(W_l)+\epsilon}, \quad \phi_l^{\mathrm{SD}} =\frac{\operatorname{std}_t(r_{l,t})}{\operatorname{mean}_t(r_{l,t})+\epsilon}.
\end{gathered}
\label{eq:proxy_scores}
\end{equation}
$Y_l^{\mathrm Q}(x)$ (W4A4) and $Y_l^{\mathrm{FP}}(x)$ (full-precision) are outputs of layer $l$ for the same input, and the expectation is over calibration samples. The function $q_{99.9}$ denotes the 99.9th percentile, and RMS denotes the root mean square. For StepDrift, $r_{l,t}=q_{99.9}(|X_{l,t}|)$, where $X_{l,t}$ denotes layer activations at denoising step $t$. The constant $\epsilon>0$ stabilizes the denominators.

\begin{figure}[t]
    \centering
    \includegraphics[width=\linewidth]{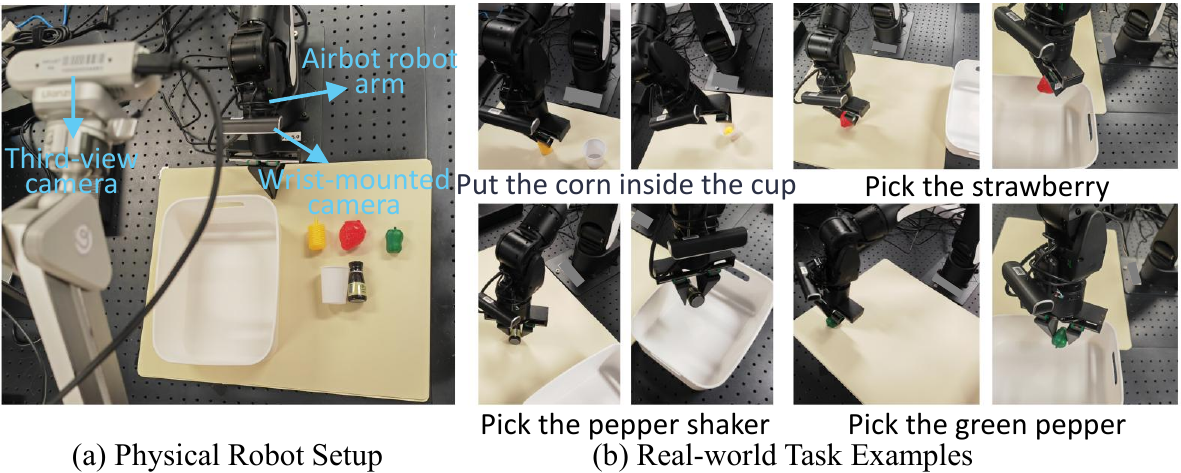}
    \vspace{-12pt}
    \caption{
    Physical robot setup (an Airbot robot arm, wrist-mounted camera, and third-person view camera) and real-world task demonstrations.
    }
    \label{fig_real_robot}
\end{figure}

\subsection{Experimental Results} \label{sec_4_2}

\textbf{Simulation Results.} Table~\ref{tab:main_results} reports success rates under four MLP/attention BF16 retention settings for $\pi_{0.5}$ and six for CogACT.
Detailed breakdowns are shown for three $\pi_{0.5}$ settings and two CogACT settings due to space limit; the remaining settings report average success rates and differences from EASE. 
Superscripts on Avg. report across-seed standard deviations from separate 10-seed evaluations.

On $\pi_{0.5}$ with LIBERO, EASE achieves the highest average success under all four retention settings. At 10\% MLP/30\% attention, EASE reaches 93.33\% average success, outperforming the baselines by 1.29--8.48 percentage points. Its average success reaches 95.74\% at 60\% MLP/50\% attention.
On CogACT with SimplerEnv, EASE achieves 65.88\% average success at both 10\%/30\% and 60\%/50\% settings, exceeding the strongest external baseline by 5.92 percentage points in each setting.
Across all settings in Table~\ref{tab:main_results}, EASE outperforms the strongest external baseline by 0.44--8.06 percentage points and achieves the highest or tied-highest success.

\textbf{Precision-Wise Parameter Matching.} 
We additionally evaluate all Table~\ref{tab:main_results} settings, matching BF16 weight-parameter and layer counts to EASE separately within MLP and attention (also matching INT4 weight counts).
Each method maximizes the sum of its retained-layer sensitivity scores under these constraints.
Aggregated over these settings, EASE improves success over DA-PTQ and QVLA by 5.73 and 7.12 percentage points on CogACT, and 1.39 and 1.32 points on $\pi_{0.5}$.

\textbf{Combination with Quantization Procedure.} EASE guides layer-wise precision allocation and can complement quantization procedures (such as rotation and scaling) operating within that allocation. We examine this compatibility by combining EASE-guided allocation with HoloQ-VLA's quantization procedure~\cite{wangOQVLARobustQuantization2026}. 
Keeping the EASE-derived allocations unchanged, this combination improves average LIBERO success by 0.06--2.38 percentage points over EASE alone across the four LIBERO settings listed in Table~\ref{tab:main_results}.

\textbf{Ablation Study.} To assess contributions of horizon-wide composition, configuration-aware execution cost, and component balancing, we evaluate three ablations (Table~\ref{tab:main_results}). \textit{StepWise} replaces horizon-wide composition with independent evaluations of per-step motion discrepancies and sums their costs. \textit{w/o config-aware} replaces $\Lambda_\mu(q)$ with $I_6$, retaining horizon-wide composition and component balancing. \textit{w/o balancing} disables balancing of heterogeneous action components.

Comparison with \textit{StepWise} highlights the benefit of horizon-wide composition. EASE jointly evaluates how perturbations reinforce or partially cancel across execution steps, whereas \textit{StepWise} sums independently evaluated per-step costs. Ignoring these interactions may have little effect in some cases but can lose important sensitivity information in others. For example, EASE and \textit{StepWise} achieve identical success on SimplerEnv-Spoon at 10\% MLP/30\% attention. In contrast, EASE outperforms \textit{StepWise} by 12.59 percentage points on SimplerEnv-Stack-Cube under the same setting and by 2.27 points on LIBERO-Long at 60\% MLP/50\% attention.

Removing either inertia-based execution weighting or component balancing reduces average task success across all settings, demonstrating the benefit of both components for EASE-guided mixed-precision quantization.

\begin{table}[t]
\centering
\caption{Airbot results with $\pi_{0.5}$ (successes/40 trials; Avg. in \%).}
\label{tab:real_robot}
\vspace{-8pt}
\begingroup
\scriptsize
\setlength{\tabcolsep}{2pt}
\renewcommand{\arraystretch}{1.05}
\begin{tabular}{lccccc}
\toprule
\textbf{Method} & \textbf{Corn into cup} & \textbf{Strawberry}
& \textbf{Pepper shaker} & \textbf{Green pepper} & \textbf{Avg.} \\
\midrule
Full precision & \textbf{21/40} & \textbf{36/40} & \textbf{27/40} & 27/40 & \textbf{69.38} \\
DA-PTQ         & 16/40 & 32/40 & 20/40 & \textbf{29/40} & 60.63 \\
QVLA           & 19/40 & 33/40 & 22/40 & 24/40 & 61.25 \\
\rowcolor{EASEgray}
\textbf{EASE (Ours)} & \textbf{21/40} & 34/40 & 23/40 & \textbf{29/40} & 66.88 \\
\bottomrule
\end{tabular}
\vspace{-8pt}
\endgroup
\end{table}

\textbf{Real-World Robot Deployment.} We evaluate EASE-guided mixed-precision quantization of $\pi_{0.5}$ on an Airbot robot arm across four tasks (Fig.~\ref{fig_real_robot}), comparing with DA-PTQ, layer-wise adaptation of QVLA, and a full-precision reference. Each method is evaluated in 40 trials per task: four trials at each of the same ten initial object placements. With 30\% of both MLP and attention layers retained in BF16 and identical settings across the quantized methods, EASE achieves 66.88\% average success, compared with 60.63\% for DA-PTQ, 61.25\% for QVLA, and 69.38\% for full precision (Table~\ref{tab:real_robot}).

\begin{table}[t]
\centering
\caption{Calibration time and peak GPU memory ($N=512$, $H=8$).}
\vspace{-8pt}
\label{tab:calibration_cost}
\begingroup
\scriptsize
\setlength{\tabcolsep}{2.5pt}
\renewcommand{\arraystretch}{0.95}
\begin{tabular}{@{}lcccc@{}}
\toprule
& \multicolumn{2}{c}{$\pi_{0.5}$ (126 layers)} & \multicolumn{2}{c}{CogACT (48 layers)} \\
\cmidrule(lr){2-3}\cmidrule(l){4-5}
\textbf{Method} & \shortstack{Time (s)} & \shortstack{PeakMem (GiB)} & \shortstack{Time (s)} & \shortstack{PeakMem (GiB)} \\
\midrule
\rowcolor{EASEgray}
\textbf{EASE (Ours)} & 810.7 & 15.6 & 633.9 & 8.5 \\
DA-PTQ & 524.2 & 15.6 & 329.6 & 8.5 \\
Action-MSE & 536.8 & 15.6 & 344.6 & 8.5 \\
QVLA & 13733.3 & 10.3 & 3876.9 & 8.3 \\
Layer-nMSE & 1415.2 & 10.3 & 416.3 & 8.3 \\
W-Outlier & 134.5 & 10.3 & 174.3 & 7.9 \\
StepDrift & 1282.1 & 10.3 & 398.9 & 8.3 \\
\midrule
StepWise & 791.4 & 15.6 & 335.4 & 8.5 \\
w/o config-aware & 787.1 & 15.6 & 350.6 & 8.5 \\
w/o balancing & 619.8 & 15.6 & 358.1 & 8.5 \\
\bottomrule
\end{tabular}
\endgroup
\end{table}

\textbf{Calibration Cost.} Table~\ref{tab:calibration_cost} reports calibration time and peak GPU memory. 
Scoring based on weight statistics is fastest, whereas QVLA takes the longest as it repeatedly generates actions for individual layer interventions. EASE requires more calibration time than simpler gradient-based criteria, with comparable peak memory. Its execution-aware sensitivity estimation is performed offline and adds no execution-cost evaluation during deployment.

\textbf{Inference Efficiency.} With native W4A4 kernels in quantized action layers, EASE-guided quantization reduces inference latency by 26.5--30.4\% for $\pi_{0.5}$ and 27.0--38.7\% for CogACT compared with their full-precision models. Peak GPU memory usage decreases by 23.9--26.4\% and 60.7--61.3\%. Each configuration is measured over 60 inference calls.

\section{Conclusion}
EASE combines horizon-wide motion composition and configuration-aware weighting to estimate layer-wise sensitivity and guide mixed-precision VLA quantization without task-level rollouts. Across all evaluations, it improves average task success by 0.44--8.06 percentage points over the strongest evaluated external baseline, with real-robot validation.

\bibliographystyle{IEEEtranS}
\bibliography{reference}

\end{document}